\documentclass[10pt,twocolumn,letterpaper]{article}

\usepackage[pagenumbers]{cvpr}

\usepackage{algorithm}
\usepackage{algorithmic}

\definecolor{cvprblue}{rgb}{0.21,0.49,0.74}
\usepackage[pagebackref,breaklinks,colorlinks,allcolors=cvprblue]{hyperref}

\def\confName{CVPR}
\def\confYear{2027}

\title{Real-Time Computer Use Agents with Asymmetric Self-Play}

\author{
    Rongjie Huang \quad
    Ao Qu \quad
    Kaichen Zhou \quad
    Paul Pu Liang \\
    Massachusetts Institute of Technology
}

\begin{document}
\maketitle
\begin{abstract}
Computer-use agents (CUAs) increasingly solve complex tasks, but inference latency limits their use in interactive and real-time environments, which keeps changing while the agent reasons. Smaller models act faster but struggle with planning and error recovery, and pairing them with stronger models usually relies on slow, blocking orchestration. We introduce \textbf{SpeedCUA}, an asymmetric executor-supervisor agent designed for real-time computer use. A 4B executor performs GUI and coding actions, while a 27B supervisor provides plans and corrective guidance, reviews task completion, and takes over difficult tasks. To enhance model collaboration, we propose \textbf{Collaborative Self-Play} reinforcement learning (RL): each RL round collects collaborative rollouts, updates the supervisor with the executor frozen, and then updates the executor with the new supervisor frozen. To optimize completion speed alongside task success, both models share a reward that combines task success with a bonus for completing the task in fewer steps. Under the \textit{cua-speedrun} protocol, SpeedCUA achieves state-of-the-art task scores among specialized CUA models with comparable size on OSWorld-Verified and OSWorld~2.0, while completing tasks substantially faster than baselines. On Realtime-Bench, it presents outperformed capabilities in interactive and real-time web and game tasks, compared to both general and specialized CUA models.
\end{abstract}

\section{Introduction}
\label{sec:intro}

\begin{figure}[t]
  \centering
  \includegraphics[width=1.\linewidth]{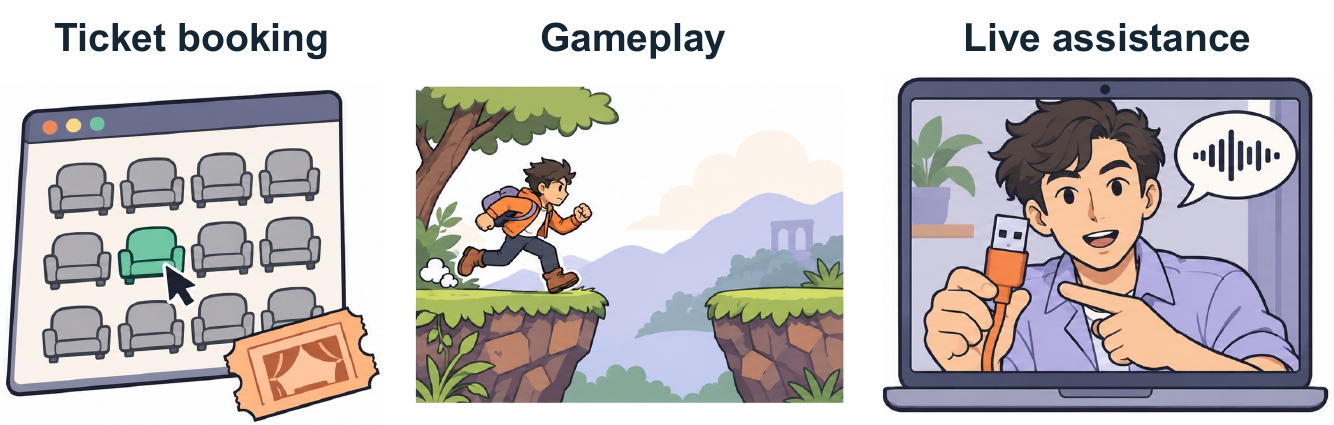}
  \vspace{-2mm}
  \caption{\textbf{Realtime computer-use agents.} Agents must act and respond before opportunities disappear or the interaction context changes. From left to right: \textbf{Ticket booking:} Reserve the last seat before someone else books it. \textbf{Gameplay:} Jump before the runner reaches the platform edge. \textbf{Live assistance:} Answer ``This one?'' while the user is still pointing to the connector.}
  \label{fig:realtime}
 \vspace{-2mm}
\end{figure}

Computer-use agents (CUAs) are increasingly capable of completing complex, long-horizon workflows~\cite{xie2024osworld,yuan2026osworld2}. Yet task competence alone does not ensure timely interaction: time-sensitive applications such as ticket booking, gameplay, and live assistance require agents to act before the opportunity passes~\cite{lin2024streamingbench,tang2026realtimebench} (Figure~\ref{fig:realtime}). Recent benchmarks measure end-to-end completion time alongside task success~\cite{aggarwal2026cuaspeedrun} and show that performance degrades substantially when environments keep evolving~\cite{tang2026realtimebench,aggarwal2026gymanythingrt}. Interactive CUAs must therefore be prompt as well as competent.

Smaller models offer a direct route to the low latency that real-time interaction requires, and they are increasingly capable: Claude Haiku 4.5 delivers coding performance comparable to Claude Sonnet 4 at more than twice the speed~\cite{anthropic2025haiku45}. Building a real-time CUA on a small model raises two challenges: 1) smaller models still fall short in the planning, reasoning, and error recovery needed for reliable task completion: OpenCUA-7B reports a success rate of 26.6\% on OSWorld-Verified, compared with 34.8\% for OpenCUA-32B~\cite{wang2025opencua}. 2) pairing a small model with a larger one can narrow this gap, but existing orchestration frameworks~\cite{agashe2025agents2,song2025coact1,koh2026multiagent} primarily coordinate models through prompting and role assignment rather than optimizing them to adapt to each other. Moreover, effective collaboration must be learned: the small model typically waits for the larger one at each step~\cite{yang2025gta1,wu2026planner}, blocking execution and losing the small model's speed advantage.

In this work, we introduce \textbf{SpeedCUA}, an asymmetric executor--supervisor agent for real-time computer use. SpeedCUA is the capable of real-time interaction, which acts fast enough to keep pace with an evolving environment and approach task competence. To act within the time windows of real-time tasks while preserving task-solving capability, we pair a 4B executor that performs GUI and coding actions with a 27B supervisor that provides plans and corrective guidance, reviews task completion, and takes over difficult tasks. To keep the large model's latency from blocking each action, the supervisor delivers plans and corrections asynchronously while the executor keeps acting. To enhance model collaboration, we propose \textbf{Asymmetric Collaborative Self-Play} reinforcement learning (RL). Unlike prior multi-model systems that coordinate through prompting or hand-designed orchestration~\cite{agashe2025agents2,song2025coact1}, SpeedCUA trains both policies through self-play: each RL round collects joint rollouts, updates the supervisor with the executor frozen, and then updates the executor with the new supervisor frozen. To optimize completion speed alongside task success, both models share a reward that combines task success with a bonus for completing the task in fewer steps. In collaborative self-play, the supervisor learns to tailor its guidance and interventions to the executor's evolving capabilities, while the executor learns to use that assistance effectively.

Under the cua-speedrun~\cite{aggarwal2026cuaspeedrun} protocol, SpeedCUA achieves a task score of \textbf{65.6}\% on OSWorld-Verified in \textbf{146.2}\,s per task. Compared with the 27B-only baseline, it provides a \textbf{2.14}$\times$ speedup with a 3.0-point score gain (65.6\% vs.\ 62.6\%). On OSWorld~2.0, it scores \textbf{26.5}\% in \textbf{2568.5}\,s, a \textbf{1.67}$\times$ speedup over the 27B-only baseline. On real-time interaction where the environment keeps advancing during inference, SpeedCUA achieves a zero-shot success rate of \textbf{35.0}\% on Realtime-Bench~\cite{tang2026realtimebench}, with 5 of 12 web tasks and 2 of 8 game tasks completed, exceeding the strongest baselines. Our contributions are as follows:
\begin{itemize}
    \item We introduce SpeedCUA, an asymmetric executor--supervisor agent that pairs a 4B executor with a 27B supervisor through asynchronous collaboration for real-time computer use.
    \item We propose Asymmetric Collaborative Self-Play RL, which trains the executor and supervisor through asynchronous rollouts and policy updates that combines task success and the number of steps, enabling both models to adapt to their evolving partner.
    \item We demonstrate a 2.14$\times$ speedup over the 27B-only baseline on OSWorld-Verified with a 3.0-point score gain, characterize the score--time trade-off on OSWorld~2.0, and evaluate zero-shot generalization to real-time web and game tasks.
\end{itemize}

\section{Related Work}
\label{sec:related_work}

\subsection{Efficient Computer-Use Agents}
\label{sec:rw_efficient_cua}

The efficiency of computer-use agents depends on the cost of each inference step, the granularity of their actions, and the number of steps they take to complete a task. UI-TARS~\cite{qin2025uitars} and OpenCUA~\cite{wang2025opencua} offer models at multiple scales, with compact variants that require less computation but achieve lower task success rates. UltraCUA~\cite{yang2025ultracua} addresses action granularity by replacing sequences of low-level GUI actions with programmatic tool calls, shortening trajectories and accelerating execution. To assess efficiency, cua-speedrun~\cite{aggarwal2026cuaspeedrun} measures task performance, elapsed time, and cost under standardized conditions, showing that additional reasoning shorten total task time by avoiding repeated actions. Realtime-Bench~\cite{tang2026realtimebench} reports the cost of 30 web tasks and 20 game tasks including decisions with narrow action windows. In this work, we train the asymmetric self-play CUA to collaborate asynchronously so that the executor can continue acting while the supervisor plans or diagnoses errors. We evaluate through task success rates and execution time on desktop benchmarks and zero-shot Realtime-Bench.

\subsection{Model Collaboration and Adaptation}
\label{sec:rw_model_swarms}

Models with complementary capabilities collaborate through routing, adaptation, and role assignment. For computer use, Agent S2~\cite{agashe2025agents2} pairs generalist planning modules with specialist grounding models, while CoAct-1~\cite{song2025coact1} uses an orchestrator to delegate subtasks to either a GUI operator or a programmer that executes Python or Bash code. Another line of work lets a fast model keep acting while a slower one reasons in the background: dual-system VLAs~\cite{hirt,fisvla}, AgileThinker~\cite{agilethinker} and DPT-Agent~\cite{dptagent} in real-time games, and the Latent Bridge~\cite{latentbridge}, which couples a $\sim$15\,Hz actor to a $\sim$1\,Hz reasoner on Atari. None of these trains both models with RL for desktop computer use. SpeedCUA adopts the non-blocking structure, extends the slow model's role from advice to completion review and takeover, and trains both policies under it.

\subsection{Self-Play for LLMs}
\label{sec:rw_selfplay}

Self-play generates curricula, as when Absolute Zero~\cite{zhao2025absolutezero} trains one model to propose and solve code-verifiable tasks, or teaches coordination, as in Off-Belief Learning~\cite{hu2021offbelief} for Hanabi. For cooperating policies, HAPPO~\cite{happo} updates heterogeneous agents sequentially, CoMAS~\cite{xue2025comas} co-evolves language agents with LLM-judge rewards, Hi-Agent~\cite{hiagent} jointly optimizes a high-level reasoner and a low-level actor for mobile control, and SWIRL~\cite{swirl} alternates updates between a mobile GUI planner and executor, freezing one while training the other. In contrast, SpeedCUA leverages two policies that differ in capacity, and rollouts are collected under asynchronous execution. Across rounds, the supervisor learns to tailor its guidance to the executor's current capabilities, and the executor learns to act on that guidance.

\section{Method}
\label{sec:method}

\begin{figure*}[t]
  \centering
  \vspace{-2mm}
  \includegraphics[width=0.8\linewidth]{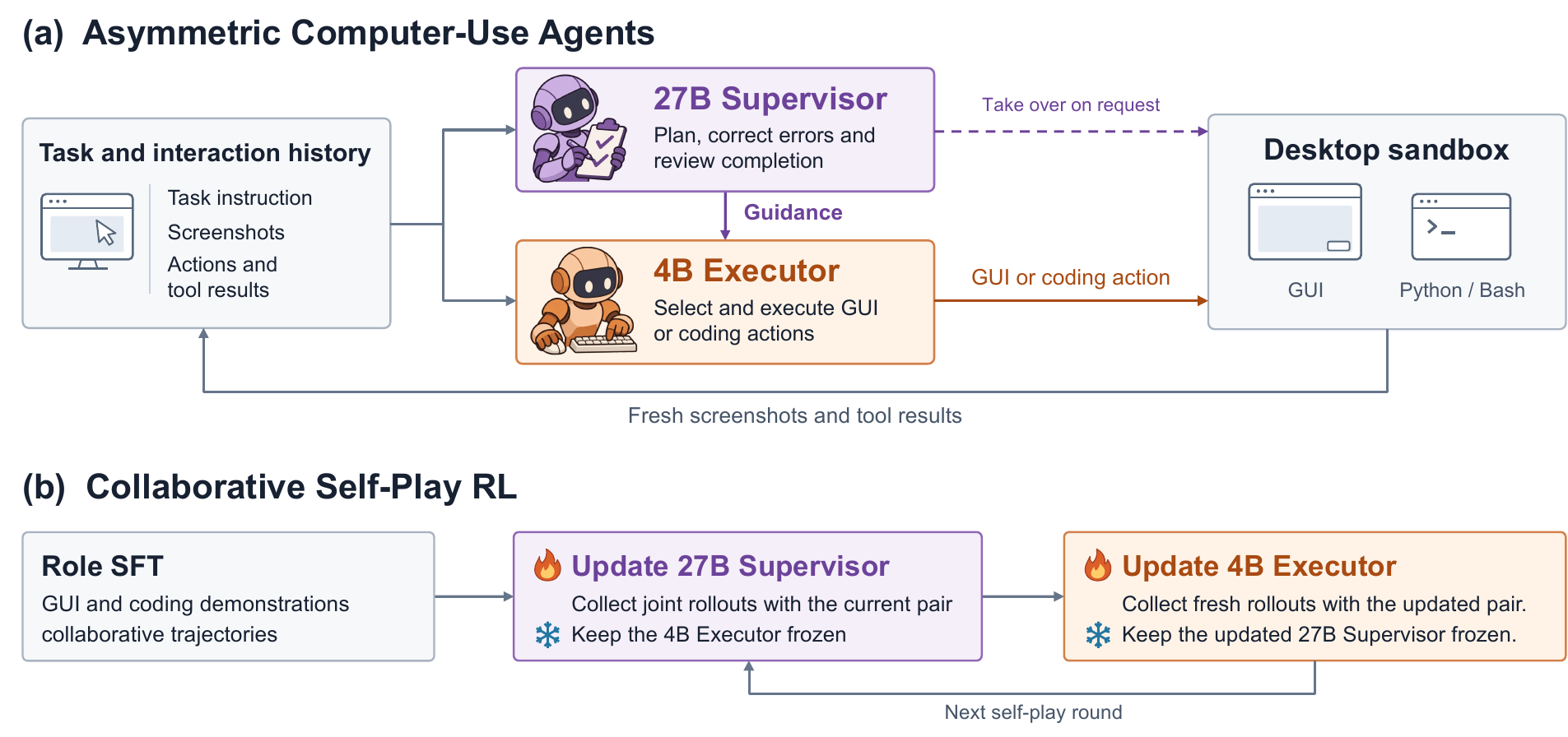}

  \caption{\textbf{SpeedCUA Overview.} (a) \textbf{Asymmetric agents.} A 4B executor performs GUI and coding actions, while a 27B supervisor provides plans and corrective guidance, reviews task completion, and takes over difficult tasks. (b) \textbf{Collaborative self-play RL.} Collaborative RL first updates the supervisor with the executor frozen, and then updates the executor with the new supervisor frozen.}
    \label{fig:method}
      \vspace{-2mm}
\end{figure*}

We propose \textbf{SpeedCUA}, an asymmetric executor-supervisor agent for real-time computer use (Figure~\ref{fig:method}). A 27B supervisor provides plans and corrective guidance, reviews task completion, and takes over difficult tasks. Conditioned on high-level guidance, a faster 4B executor performs the GUI and coding actions that directly change the environment. The supervisor delivers its guidance asynchronously, so the executor keeps acting while the supervisor reasons.

To enhance collaboration between asymmetric executor and supervisor, we introduce \textbf{Asymmetric Collaborative Self-Play} reinforcement learning (RL). We formulate training as an iterative process in which the two policies generate joint experience, learn from shared task feedback, and then interact with their updated partner. Unlike prior multi-model systems that coordinate through prompting or designed orchestration~\cite{agashe2025agents2,song2025coact1}, SpeedCUA trains both policies as follows: 1) To establish the executor and supervisor roles, we use role-specific prompts and warm up with supervised fine-tuning (SFT) on desktop trajectories that the pair generates jointly. 2) In RL, we alternate policy updates where the supervisor is updated with the executor frozen, and then the executor is updated with the new supervisor frozen. 3) To optimize completion speed, models share a reward that combines task success with a bonus for completing the task in fewer steps. In asymmetric collaborative self-play, the supervisor learns to tailor its guidance and interventions to the executor’s evolving capabilities, while the executor learns to use that assistance effectively.

\subsection{Asymmetric Model}
\label{sec:collaboration}

Let $g$ denote the task instruction and $h_t$ the interaction history available at decision step $t$, including screenshots, previous actions, and execution feedback. We denote the 4B executor by $\pi^E_\theta$ and the 27B supervisor by $\pi^S_\phi$, and let $\mathcal{M}_t$ denote the active supervisory guidance available to the executor before decision step $t$. The executor samples its next action as
\begin{equation}
a_t \sim \pi^E_\theta(\cdot \mid g, h_t, \mathcal{M}_t).
\end{equation}
The supervisor reasons over the task instruction and the observed execution history to provide plans, diagnose mistakes, and assess completion. Both models share task objective with asymmetry model capacity, responsibilities, and action spaces.

\paragraph{4B executor: GUI and coding actions.}
The executor operates the desktop through GUI actions, task-control actions, and executable Python or Bash commands. Each coding action returns an exit status, standard output, standard error, and a new observation, so that subsequent decisions can draw on both programmatic feedback and the resulting desktop state. To keep the executor's context compact~\cite{xue2026evocua}, we retain at most four past observations: when a turn leaves this visual window, its screenshot is dropped while its action is kept in a textual action history. The complete action inventory is provided in the Appendix.

\paragraph{27B supervisor: planning, correction, and review.}
The supervisor produces structured responses with four fields, \texttt{status}, \texttt{reason}, \texttt{advice}, and \texttt{checks}, which convey the supervisory decision, its rationale, actionable guidance, and completion assessments, respectively. Table~\ref{tab:supervision} lists the supervisor's invocation modes and the statuses it can return. The \texttt{intervene} status supports both proactive planning and corrective guidance, while \texttt{checks} associates each task requirement with a verification and its supporting evidence. Each supervisor receives at most six distinct screenshots: the current desktop view and up to five images from the executor's latest input window, deduplicated by content. The original task and previously delivered guidance remain available as text.

\paragraph{Asynchronous harness.}
To keep the supervisor's latency from blocking execution, the harness runs the two models concurrently: the executor continues acting while background supervisor calls are in flight, and their responses are incorporated at executor decision boundaries. Appendix~\ref{app:asymmetric_action} specifies the scheduling and control-flow rules. Table~\ref{tab:supervision} summarizes the supervision interface, and the controller coordinates planning, monitoring, review, and takeover as follows:
\begin{itemize}
    \item \textbf{Plan} (non-blocking). A \texttt{plan} call is issued when the task starts.
    \item \textbf{Watch} (non-blocking). Background \texttt{watch} calls assess progress, provide corrective guidance, or propose completion.
    \item \textbf{Review} (blocking). A \texttt{review} call assesses a completion claim and either accepts it or returns missing requirements and recovery instructions.
    \item \textbf{Takeover} (blocking). The controller pauses the executor and switches the 27B policy to direct GUI and coding execution. On handback, the executor receives an updated observation and takeover feedback.
\end{itemize}

\begin{table}[t]
\centering
\small
\caption{Execution and supervision actions in asymmetric executor-supervisor SpeedCUA. }
\begin{tabular}{@{}p{0.30\linewidth}p{0.65\linewidth}@{}}
\toprule
Mode / action & Function \\
\midrule
\multicolumn{2}{@{}l}{\emph{Execution: 4B executor / 27B operator}} \\
GUI actions & Move, click, and drag the pointer; press, hold, or release keys; type text and scroll. \\
Coding & Execute Python or Bash; return the exit status, standard output/error, and a new observation. \\
\midrule
\multicolumn{2}{@{}l}{\emph{Supervision: 27B supervisor}} \\
\texttt{plan} & Return \texttt{intervene} with an initial plan and operational guidance. \\
\texttt{watch} & Return \texttt{ok} to continue, \texttt{intervene} to correct, or \texttt{complete} to propose completion. \\
\texttt{review} & Assess a completion claim; return \texttt{complete} with evidence or \texttt{intervene} with missing requirements and recovery instructions. \\
\texttt{verify} (optional) & Additional verification mode; disabled in the configurations described in Appendix~\ref{app:review_takeover}. \\
\bottomrule
\end{tabular}

\label{tab:supervision}
\end{table}

\subsection{Rollout and SFT}
\label{sec:cooperative_sft}
To establish the executor and supervisor roles, we warm up SFT on role-specific rollouts: 1) We construct verifiable computer-use tasks~\cite{wang2026cuagym,aggarwal2026gymanythingturnsoftwareagent} with a generator--discriminator pipeline: a generator agent builds the initial and goal environment states of each task, and a discriminator agent writes a programmatic reward function that checks completion. The two agents iterate adversarially, and only tasks that pass a final filter of LLM majority voting and agent test runs are kept. 2) We use multimodal large language models (MLLMs) with role-specific prompts to roll out these tasks in the sandbox, recording GUI actions, coding actions, and their observed outcomes.

For each role $r\in\{E,S\}$, we construct a dataset $\mathcal D_r$ of training examples $(c,y,m)$, where $c$ contains the task instruction, the role-specific prompt, and the interaction history available before the response; $y$ is the target response for that role; and $m_j\in\{0,1\}$ indicates whether token $y_j$ is supervised. With $\psi_E=\theta$ and $\psi_S=\phi$, we minimize
\begin{equation}
\begin{aligned}
&\mathcal L_{\mathrm{SFT}}^r(\psi_r)\\
&\quad=-\mathbb E_{(c,y,m)\sim\mathcal D_r}
\left[
\sum_{j=1}^{|y|}
m_j\log\pi_{\psi_r}^r(y_j\mid c,y_{<j})
\right].
\end{aligned}
\label{eq:cooperative_sft}
\end{equation}

Through SFT, the executor learns to condition on the supervisor's guidance and to request a handover when it encounters a difficult task, upon which the supervisor takes over execution with GUI and coding actions. The role-specific system prompts are provided in the Appendix.

\subsection{Collaborative Self-Play RL}
\label{sec:asymmetric_rl}

Starting from the SFT policies $(\theta_0,\phi_0)$, we optimize the executor and supervisor through collaborative self-play RL (Algorithm~\ref{alg:asymmetric_selfplay}). In each round, the two models take turns in optimization: the 27B supervisor is trained first while the 4B executor stays frozen, and the 4B executor is then trained while the updated 27B supervisor stays frozen. Self-play exposes each model to its partner's evolving behavior, encouraging complementary strategies and learned coordination through iterative refinement. The supervisor learns to tailor its guidance and interventions to the executor's evolving capabilities, while the executor learns to use that assistance effectively.

\paragraph{Verifiable reward.}
To obtain reliable training signals, we score each rollout with a programmatic reward function that checks the final environment state. Such code-based rewards are deterministic and reproducible, avoiding the noise that LLM judges introduce into policy optimization. Let $S(\tau)\in[0,1]$ denote the evaluator's terminal score, which equals 1 for full completion and awards partial credit for each satisfied sub-criterion, and let $N(\tau)$ be the number of environment-action steps in the rollout, with step budget $H>0$ and $0\leq N(\tau)\leq H$. To optimize completion speed alongside task success, both models share the reward
\begin{equation}
R(\tau)=S(\tau)\left[1+\lambda\left(1-\frac{N(\tau)}{H}\right)\right],
\qquad \lambda\geq0,
\label{eq:team_reward}
\end{equation}
which scales the task score by a bonus of up to $\lambda$ for completing the task in fewer steps. The ablation without the step bonus sets $\lambda=0$ while retaining the same step budget.

\paragraph{Group-relative advantage.}
For each rollout batch, we sample $B$ training tasks and collect $n$ joint rollouts per task. For task $q$, let $\mathcal I_q$ index the rollouts with valid evaluation outcomes. Because the evaluator awards partial credit, rollouts of the same task receive different rewards even when none fully succeeds, so comparing rollouts within a group remains informative on hard tasks. For each nonempty group, we center trajectory rewards by the group mean without scaling by the group standard deviation~\cite{liu2025understanding}:
\begin{equation}
\widehat A_i=R(\tau_i)-\frac{1}{|\mathcal I_q|}
\sum_{j\in\mathcal I_q}R(\tau_j),
\qquad i\in\mathcal I_q.
\label{eq:team_advantage}
\end{equation}
Each generated response selected for optimization inherits the advantage of its joint trajectory, and all of its target tokens receive the same task-level feedback.

\paragraph{Policy optimization.}
In each phase, only the active role $r\in\{E,S\}$ is updated. Let $\mathcal T_r$ index its target tokens, i.e., the tokens of its generated responses selected for optimization across valid rollouts. Each index $\ell$ identifies a token $y_\ell$, its preceding context $c_\ell$, and the trajectory $i(\ell)$ it belongs to, where the context contains the response prefix together with the task, observation, and information available at that point. Let $\psi$ denote the active parameters, with $\psi=\theta$ for the executor and $\psi=\phi$ for the supervisor, and let $\psi_{\mathrm{old}}$ be the fixed snapshot of these parameters that generated the current rollouts. The token-level probability ratio is
\begin{equation}
\rho_\ell^r(\psi)=
\frac{\pi^r_\psi(y_\ell\mid c_\ell)}
{\pi^r_{\psi_{\mathrm{old}}}(y_\ell\mid c_\ell)}.
\label{eq:role_ratio}
\end{equation}
To keep each update close to the policy that generated the rollouts, we maximize the PPO-style clipped objective~\cite{schulman2017proximal}, averaged over the active role's target tokens:
\begin{equation}
\begin{aligned}
&\mathcal J_r(\psi)
=\frac{1}{|\mathcal T_r|}\sum_{\ell\in\mathcal T_r}
\min\Bigl[
\rho_\ell^r(\psi)\widehat A_{i(\ell)},\\
&\qquad
\operatorname{clip}\!\bigl(\rho_\ell^r(\psi),1-\epsilon,1+\epsilon\bigr)
\widehat A_{i(\ell)}
\Bigr],
\end{aligned}
\label{eq:role_objective}
\end{equation}
where $\epsilon$ controls the clipping range and $\widehat A_{i(\ell)}$ is the advantage of the token's trajectory from Eq.~\eqref{eq:team_advantage}.

\begin{algorithm}[t]
\caption{Asymmetric Collaborative Self-Play RL}
\label{alg:asymmetric_selfplay}
\small
\begin{algorithmic}[1]
\STATE \textbf{Input:} SFT parameters $(\theta_0,\phi_0)$;
training task pool $\mathcal D$.
\STATE \textbf{Settings:} rounds $K$; updates per phase $U_S,U_E$;
$B$ tasks per batch; $n$ rollouts per task.

\FOR{$k=0,\ldots,K-1$}
    \STATE \textbf{Supervisor phase:}
    freeze $\theta_k$ and initialize $\phi\leftarrow\phi_k$.
    \FOR{$u=1,\ldots,U_S$}
        \STATE Save the behavior-policy snapshot
        $\phi_{\mathrm{old}}\leftarrow\phi$.
        \STATE Sample $B$ tasks from $\mathcal D$ and collect
        $n$ joint rollouts per task using
        $(\theta_k,\phi_{\mathrm{old}})$.
        \STATE Compute rewards and group-centered advantages
        from valid rollouts using
        Eqs.~\eqref{eq:team_reward}--\eqref{eq:team_advantage}.
        \STATE Update $\phi$ using $\mathcal J_S(\phi)$
        if $\mathcal T_S\neq\varnothing$,
        keeping $\phi_{\mathrm{old}}$ fixed.
    \ENDFOR
    \STATE Set $\phi_{k+1}\leftarrow\phi$.

    \STATE \textbf{Executor phase:}
    freeze $\phi_{k+1}$ and initialize $\theta\leftarrow\theta_k$.
    \FOR{$u=1,\ldots,U_E$}
        \STATE Save the behavior-policy snapshot
        $\theta_{\mathrm{old}}\leftarrow\theta$.
        \STATE Sample $B$ tasks from $\mathcal D$ and collect
        $n$ joint rollouts per task using
        $(\theta_{\mathrm{old}},\phi_{k+1})$.
        \STATE Compute rewards and group-centered advantages
        from valid rollouts using
        Eqs.~\eqref{eq:team_reward}--\eqref{eq:team_advantage}.
        \STATE Update $\theta$ using $\mathcal J_E(\theta)$
        if $\mathcal T_E\neq\varnothing$,
        keeping $\theta_{\mathrm{old}}$ fixed.
    \ENDFOR
    \STATE Set $\theta_{k+1}\leftarrow\theta$.
\ENDFOR

\RETURN $(\pi^E_{\theta_K},\pi^S_{\phi_K})$.
\end{algorithmic}
\end{algorithm}

\section{Experiments}
\label{sec:experiments}

\begin{table*}[t]
  \centering
  \vspace{-6mm}
  \begin{minipage}[c]{0.57\textwidth}
    \centering
    \caption{Mean task score and task time on OSWorld-Verified and OSWorld 2.0 under the \textit{cua-speedrun} protocol.}
    \vspace{-1mm}
    \label{tab:osworld_results}
    \label{tab:osworld2_results}
    \footnotesize
    \setlength{\tabcolsep}{2pt}
    \begin{tabular*}{\linewidth}{@{\extracolsep{\fill}}lcrrrr@{}}
\toprule
& & \multicolumn{2}{c}{OSWorld-Verified} & \multicolumn{2}{c}{OSWorld-2.0} \\
\cmidrule(lr){3-4}\cmidrule(lr){5-6}
Model & Type & Score (\%) $\uparrow$ & Time (s) $\downarrow$ & Score (\%) $\uparrow$ & Time (s) $\downarrow$ \\
\midrule
\multicolumn{6}{@{}l}{\emph{General models}} \\
Qwen3.8-27B & 27B & 59.6 & 258.9 & 25.0 & 3954.8 \\
Claude Sonnet 5 & API & 85.6 & 695.9 & 34.0 & 4900.8 \\
GPT-5.6 Luna & API & 77.6 & 288.4 & 15.9 & 1166.6 \\
Kimi K3 & API & 79.6 & 260.7 & 33.5 & 5803.9 \\
\midrule
\multicolumn{6}{@{}l}{\emph{Specialized CUA models}} \\
UI-TARS-1.5-7B & 7B & 31.1 & 214.3 & 0.2 & 2601.1 \\
OpenCUA-32B & 32B & 43.6 & 129.5 & 2.4 & 1977.9 \\
EvoCUA-32B & 32B & 61.6 & 150.9 & 4.0 & 2612.4 \\
GUI-Owl-1.5-32B-Instruct & 32B & 57.6 & 149.4 & 2.7 & 3117.1 \\
\midrule
\multicolumn{6}{@{}l}{\emph{SpeedCUA and component controls}} \\
4B executor only  & 4B & 37.1 & 223.7 & 3.2 & 1353.7 \\
27B operator only  & 27B & 62.6 & 313.0 & 28.6 & 4301.8 \\
\textbf{SpeedCUA} & 4B+27B & 65.6 & 146.2 & 26.5 & 2568.5 \\
\bottomrule
\end{tabular*}

  \end{minipage}\hfill
  \raisebox{-4mm}{\begin{minipage}[c]{0.41\textwidth}
    \centering
    \includegraphics[width=\linewidth]{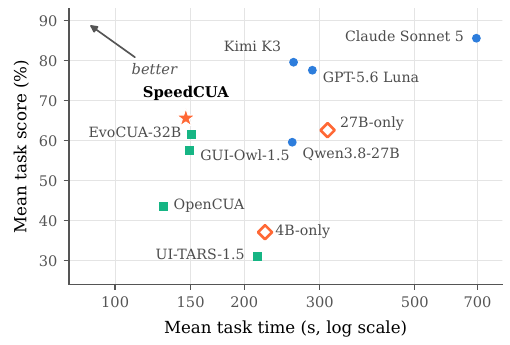}
    \captionof{figure}{\textbf{Score--time trade-off on OSWorld-Verified}. Each point shows a model's mean task score and mean task time (log scale); upper left is better. }
    \label{fig:tradeoff_verified}
  \end{minipage}}
\end{table*}

\subsection{Experimental Setup}
\label{sec:experimental_setup}

\paragraph{Data.}
For SFT warm-up, we curate 6k GUI interaction trajectories from AgentNet~\cite{wang2025opencua}, CUA-Gym~\cite{wang2026cuagym}, and synthetic tasks, covering visual grounding, desktop navigation, and task planning. We combine them with the collaborative role-specific rollouts described in Section~\ref{sec:cooperative_sft} to supervise action execution, strategic guidance, error correction, and completion review. The resulting role-specific example counts and mixture proportions are reported in Appendix~\ref{sec:experiment_data}.

We evaluate long-horizon computer-use performance on OSWorld-Verified~\cite{xie2024osworld} and OSWorld~2.0~\cite{yuan2026osworld2}, and cross-platform generalization on Windows Agent Arena~\cite{bonatti2024waa}. To assess efficiency, we follow the cua-speedrun protocol~\cite{aggarwal2026cuaspeedrun}, measuring task performance and end-to-end execution time on its 50-task OSWorld and 52-task OSWorld~2.0 subsets. To assess real-time interaction, we further evaluate zero-shot generalization on Realtime-Bench~\cite{tang2026realtimebench}, comprising 8 game tasks and 12 web tasks.

\begin{table}[t]
\centering
\vspace{-3mm}
\caption{Mean task score and task time on Windows Agent Arena.}
\vspace{-1mm}
\label{tab:windows_results}
\footnotesize
\setlength{\tabcolsep}{2pt}
\begin{tabular*}{\linewidth}{@{\extracolsep{\fill}}lrr@{}}
\toprule
Model & Score (\%) $\uparrow$ & Time (s) $\downarrow$ \\
\midrule
\multicolumn{3}{@{}l}{\emph{Specialized CUA models}} \\
UI-TARS-1.5-7B & 25.2 & 306.5 \\
OpenCUA-32B & 26.3 & 473.5 \\
EvoCUA-32B & \textbf{59.8} & 365.0 \\
GUI-Owl-1.5-32B-Instruct & 29.6 & 474.4 \\
\midrule
\multicolumn{3}{@{}l}{\emph{SpeedCUA and component controls}} \\
4B executor only & 34.4 & 255.1 \\
27B operator only & 63.9 & 311.8 \\
\textbf{SpeedCUA} & 63.8 & 266.5 \\
\bottomrule
\end{tabular*}

\end{table}

\begin{table}[t]
\centering
\vspace{-3mm}
\caption{Mean task score on Realtime-Bench.}
\vspace{-1mm}
\label{tab:realtime_results}
\footnotesize
\setlength{\tabcolsep}{3pt}
\begin{tabular*}{\linewidth}{@{\extracolsep{\fill}}lrrr@{}}
  \toprule
  Model & \shortstack{Web\\Score (\%) $\uparrow$} & \shortstack{Game\\Score (\%) $\uparrow$} & \shortstack{Overall\\Score (\%) $\uparrow$} \\
  \midrule
  \multicolumn{4}{@{}l}{\emph{General models}} \\
  Qwen3.8-27B & 0.0 & 12.5 & 5.0 \\
  Claude Sonnet 5 & 0.0 & 0.0 & 0.0 \\
  GPT-6.1 Sol & 0.0 & 12.5 & 5.0 \\
OpenAI Skydive & 91.7 & 87.5 & 90.0 \\
\midrule
\multicolumn{4}{@{}l}{\emph{Specialized computer-use agents}} \\
UI-TARS-1.5-7B & 0.0 & 0.0 & 0.0 \\
OpenCUA-32B & 0.0 & 0.0 & 0.0 \\
EvoCUA-32B & 0.0 & 0.0 & 0.0 \\
GUI-Owl-1.5-32B-Instruct & 0.0 & 0.0 & 0.0 \\
\midrule
\textbf{SpeedCUA} & 41.7 & 25.0 & 35.0 \\
\bottomrule
\end{tabular*}

\vspace{-3mm}
\end{table}

\begin{figure*}[!t]
  \centering
    \vspace{-6mm}
  \includegraphics[width=\linewidth]{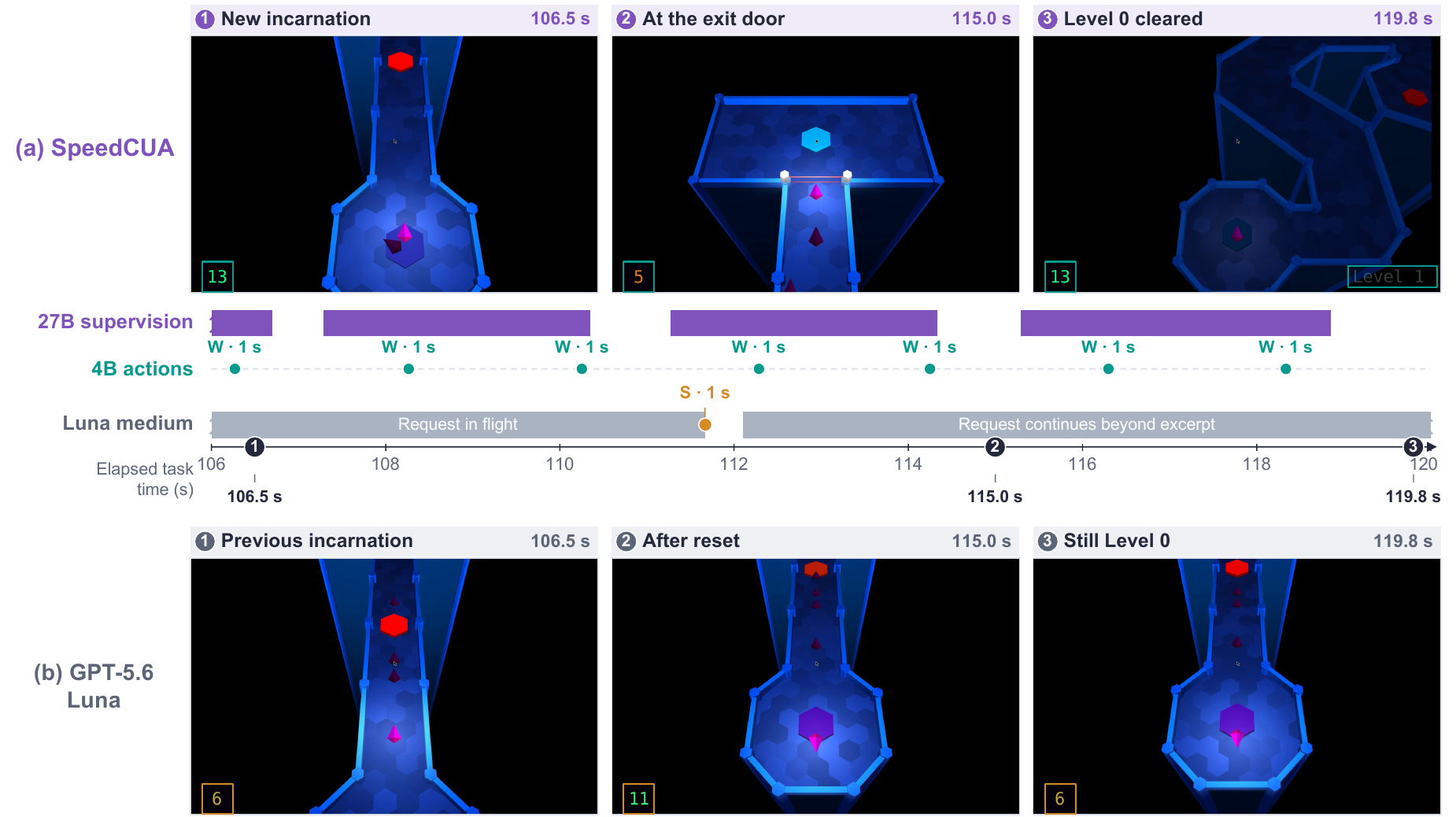}
\caption{\textbf{Real-time computer use on Realtime-Bench game task.} (a) SpeedCUA acts roughly every 2\,s while 27B supervision runs in the background and passes at 120.0\,s, whereas (b) GPT-5.6 Luna issues one action in the same 14\,s and times out at 300\,s. Frames 1-3 are marked on the time axis. Purple bars: 27B supervision requests; gray bars and orange dot: Luna requests and action. ``W/S\,$\cdot$\,1\,s'': hold forward/backward for one second.}
\vspace{2mm}
\label{fig:realtime_case}
  \par\medskip
  \includegraphics[width=\linewidth]{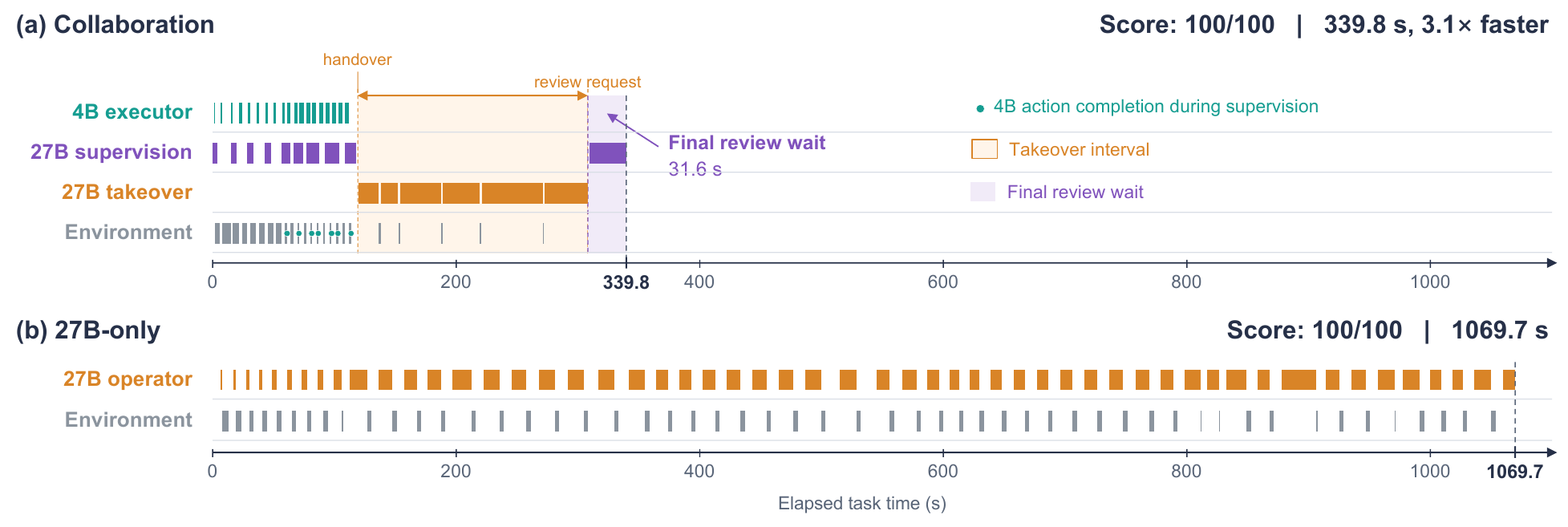}
 \caption{\textbf{Desktop computer use on OSWorld~2.0 defense scheduling task}. SpeedCUA (top) and 27B model (bottom) both score 100/100, in 339.8\,s and 1069.7\,s, respectively; Teal dots mark 4B actions that complete while a supervision request is in flight, orange shading marks the supervisor takeover, and purple shading marks the final review wait. }
    \vspace{-2mm}
  \label{fig:timeline}
\end{figure*}

\paragraph{Implementation details.}
We initialize the executor and supervisor from Qwen3.5-4B and Qwen3.8-27B~\cite{qwen2026qwen35_4b,qwen2026qwen38_27b}, respectively, and perform two epochs of SFT with a peak learning rate of $10^{-5}$ and cosine decay to $10^{-6}$. For online RL, we use a constant learning rate of $10^{-6}$ and, for each update, sample $B=32$ tasks and collect $n=8$ rollouts per task. We set the step-bonus coefficient to $\lambda=1$, the training rollout budget to $H=150$ environment-action steps, and the PPO clipping parameter to $\epsilon=0.2$. We run $K=2$ self-play rounds, each of which first optimizes the supervisor with the executor frozen and then the executor with the updated supervisor frozen, with 50 updates per phase ($U_S=U_E=50$). For evaluation under the cua-speedrun protocol, we use a common execution pipeline and environment interface across agents. Task time is measured from instruction delivery until agent termination or the task limit; it includes inference and environment interaction but excludes environment provisioning, task setup, agent initialization, and final verification. All open-weight models are served through vLLM, and desktop environments use a resolution of $1920\times1080$. Deployment settings and evaluation protocols are detailed in Appendix~\ref{sec:implementation}.

\paragraph{Baselines.}
We compare SpeedCUA against two groups of baselines. General-purpose models include Qwen3.8-27B~\cite{qwen2026qwen38_27b}, Claude Sonnet~5, GPT-5.6 Luna, GPT-6.1 Sol, and Kimi K3 (API)~\cite{moonshot2026kimik3}, where we use \texttt{medium} reasoning effort. Specialized computer-use agents include UI-TARS-1.5-7B~\cite{bytedance2025uitars15}, OpenCUA-32B~\cite{wang2025opencua}, EvoCUA-32B~\cite{xue2026evocua}, and GUI-Owl-1.5-32B-Instruct~\cite{xu2026guiowl15}. We include OpenAI Skydive~\cite{openai2026skydive},
a streaming computer-use system designed for real-time desktop interaction. We also run the final SpeedCUA asymmetric executor-supervisor pair alone, the 4B executor without supervision (4B-only) and the 27B supervisor as a direct operator (27B-only).

\subsection{Main Results}
\label{sec:main_results}

\paragraph{Performance on desktop tasks.}
Table~\ref{tab:osworld_results} reports mean task scores and task times under the \textit{cua-speedrun} protocol. On OSWorld-Verified, SpeedCUA scores \textbf{65.6}\% in \textbf{146.2}\,s per task, a \textbf{2.14}$\times$ speedup over the 27B RL baseline (313.0\,s). SpeedCUA exceeds specialized CUA baselines in task score, which improves on EvoCUA-32B by 4.0 points (65.6\% vs.\ 61.6\%) while reducing task time by 3.1\% (146.2\,s vs.\ 150.9\,s), a \textbf{1.03}$\times$ speedup. On OSWorld~2.0, SpeedCUA scores \textbf{26.5}\% in \textbf{2568.5}\,s, a \textbf{1.67}$\times$ speedup over the 27B RL baseline (4301.8\,s) with a 2.1-point score gap (26.5\% vs.\ 28.6\%). Compared with the 4B RL baseline, SpeedCUA raises the score from 3.2\% to 26.5\%, while increasing mean task time from 1353.7\,s to 2568.5\,s. Compared with frontier general-purpose models, SpeedCUA offers a competitive score-time trade-off on OSWorld-Verified, achieving a 65.6\% task score while running 1.78--4.76$\times$ faster than Kimi K3, GPT-5.6 Luna, and Claude Sonnet~5. The trade-offs are visualized in Figure~\ref{fig:tradeoff_verified}.

\paragraph{Performance on cross-platform tasks.}
Table~\ref{tab:windows_results} evaluates cross-platform transfer on Windows Agent Arena. SpeedCUA achieves a mean task score of \textbf{63.8}\% in \textbf{266.5}\,s per task. Compared with the 27B-only model (63.9\%, 311.8\,s), it achieves a similar score with a 14.5\% lower reported mean task time, corresponding to a 1.17$\times$ speedup. It also exceeds the strongest specialized baseline (EvoCUA-32B) by 4.0 percentage points while reducing mean task time by 27.0\%. Relative to the 4B baseline, the system improves the score by 29.4 percentage points with only a 4.5\% increase in mean task time.

\paragraph{Performance on real-time tasks.}
Table~\ref{tab:realtime_results} reports Realtime-Bench under the Wall Clock protocol, in which the environment keeps advancing during inference and success depends on response latency as well as decision quality. Following Realtime-Bench~\cite{tang2026realtimebench}, we evaluate each model in three independent runs on the public 20-task release, with the same nominal observation rate, time limit, and seed; prompts, history, and action. SpeedCUA achieves mean success rates of 41.7\% on web tasks and 25.0\% on game tasks, yielding an overall success rate of 35.0\%. Despite not being trained on real-time tasks, SpeedCUA operates as a real-time computer-use agent and completes time-sensitive tasks that none of the evaluated baselines can solve.

\subsection{Qualitative Analysis}
\label{sec:qualitative}

\paragraph{Case study.}
Figure~\ref{fig:realtime_case} examines a Realtime-Bench game in which each incarnation has a 13-second countdown and the agent must reach the exit door to clear a level. We compare SpeedCUA with GPT-5.6 Luna on the same task and seed over the same 14\,s of elapsed task time. SpeedCUA dispatches a forward command roughly every 2\,s, seven in total, and each is issued while a 27B supervision request is still in flight, so no command waits for the supervisor. In the same window, GPT 5.6-Luna request occupies more than 5\,s and yields one command, and its next request is still pending when the window ends; its incarnation expires, it is reset to the start of Level~0, and it eventually times out at 300\,s. In this case, SpeedCUA is both fast enough and capable enough for real-time computer use, which acts within the time window and clears the level while the slower frontier model fail to perform real-time computer-use.

\paragraph{Runtime analysis.}
Figure~\ref{fig:timeline} compares recorded timelines of SpeedCUA and the 27B-only model on an OSWorld~2.0 defense-scheduling task. Both score 100/100, but SpeedCUA takes 339.8\,s versus 1069.7\,s. The 4B executor completes the first \textbf{19} actions in \textbf{113.6}\,s, 7 of them while a supervision request is still in flight; the supervisor then takes over and finishes the task in \textbf{5} actions, whereas the 27B-only model needs \textbf{53} actions. The executor is paused during the takeover (189.1\,s) and the final review (31.6\,s). Over this long-horizon task, the gain comes from shorter trajectories and delegating routine steps to the executor; we also separate these factors over tasks in the Appendix.

This illustrates SpeedCUA's efficiency where the 4B executor handles routine steps at low latency and the 27B model is reserved for the difficult segment, and thus the task takes fewer than half the actions and about one third of the time.

\begin{table}[t]
\centering
  \vspace{-2mm}
\caption{SpeedCUA ablations. Columns report mean score (\%) and task time (s).}
  \vspace{-2mm}
\label{tab:ablation_results}
\footnotesize
\setlength{\tabcolsep}{2pt}
\begingroup
\fontsize{7.5}{9}\selectfont
\begin{tabular*}{\linewidth}{@{\extracolsep{\fill}}lrrrr@{}}
\toprule
& \multicolumn{2}{c}{\shortstack{OSWorld-Verified}} & \multicolumn{2}{c}{\shortstack{OSWorld-2.0}} \\
\cmidrule(lr){2-3}\cmidrule(lr){4-5}
Variant & Score (\%) $\uparrow$ & Time (s) $\downarrow$ & Score (\%) $\uparrow$ & Time (s) $\downarrow$ \\
\midrule
\textbf{SpeedCUA} & 65.6 & 146.2 & 26.5 & 2568.5 \\
\midrule
\multicolumn{5}{@{}l}{\emph{Training and reward}} \\
SFT only & 61.0 & 170.5 & 15.5 & 3052.9 \\
Supervisor (27B) only RL & 64.6 & 153.9 & 19.3 & 2678.1 \\
Executor (4B) only RL & 62.0 & 139.4 & 17.0 & 2887.6 \\
RL w/o step bonus ($\lambda=0$) & 65.8 & 165.3 & 26.0 & 2952.9 \\
\midrule
\multicolumn{5}{@{}l}{\emph{Collaboration and action space}} \\
w/o corrective guidance & 58.3 & 142.2 & 18.8 & 2764.3 \\
w/o completion review & 63.8 & 138.6 & 24.6 & 2439.1 \\
w/o takeover & 61.5 & 132.1 & 17.9 & 2343.7 \\
\bottomrule
\end{tabular*}
\endgroup

  \vspace{-2mm}
\end{table}

\subsection{Ablation Study}
\label{sec:ablation_study}

Table~\ref{tab:ablation_results} summarizes how alternating self-play, the step bonus, and supervisory interventions affect the balance between task score and execution time. Additional ablation protocols for asynchronous scheduling, real-time comparisons, and co-adaptation are provided in Appendix~\ref{app:additional_ablations}.

\paragraph{Asymmetric training and reward.}
We compare the full alternating self-play procedure with SFT alone, supervisor-only RL with a frozen executor, and executor-only RL with a frozen supervisor. SpeedCUA improves on SFT alone by 4.6 and 11.0 score points on OSWorld-Verified and OSWorld~2.0, respectively. It also scores higher than either one-sided RL variant on both datasets. On OSWorld~2.0, its mean task time is 2568.5\,s, 4.1\% below supervisor-only RL (2678.1\,s) and 11.1\% below executor-only RL (2887.6\,s). Removing the step bonus ($\lambda=0$) while retaining the success reward increases mean task time by 13.1\% and 15.0\% on OSWorld-Verified and OSWorld~2.0, respectively.

\paragraph{Collaboration and action space.}
We disable corrective guidance, completion review, or operator takeover individually while retaining the same task evaluator. Removing corrective guidance lowers scores by 7.3 and 7.7 points on OSWorld-Verified and OSWorld~2.0, respectively, and increases OSWorld~2.0 task time to 2764.3\,s. Removing completion review lowers scores by 1.8 and 1.9 points, while removing takeover lowers them by 4.1 and 8.6 points. Both variants shorten task time on the two benchmarks, illustrating the trade-off between cost and task performance.

\section{Conclusion}
\label{sec:conclusion}

We presented SpeedCUA, an asymmetric executor--supervisor agent for real-time computer use. A compact executor performs GUI and coding actions, while a larger supervisor provides plans and corrective guidance, reviews task completion, and takes over difficult segments. To learn collaboration, we introduced Asymmetric Collaborative Self-Play RL, where each RL round collects joint rollouts, updates the supervisor with the executor frozen, and then updates the executor with the new supervisor frozen. On OSWorld-Verified and OSWorld~2.0 under the cua-speedrun protocol, SpeedCUA achieves state-of-the-art task scores among specialized CUA models with comparable size, while completing tasks substantially faster than baselines. On Realtime-Bench, it presents outperformed capabilities in interactive and real-time web and game tasks, compared to both general and specialized CUA models.

\clearpage
\section*{LLM Usage Statement}

We used OpenAI Codex for polishing words, literature lookup, LaTeX formatting, and tabulation of results. Models used for execution, supervision, and evaluation are described in Method and Experiments. The authors retain full responsibility for the work, including the accuracy of the text, figures, citations, and results.

{
    \small
    \bibliographystyle{ieeenat_fullname}
    \bibliography{main}
}

\onecolumn
\appendix
\section{Executor Action Space}

\setcounter{table}{0}
\renewcommand{\thetable}{\thesection\arabic{table}}

Table~\ref{tab:executor_actions} lists the complete action space of the 4B executor, which consists of GUI actions and coding actions. A coding action executes Python or Bash code and returns the exit status, standard output, and standard error, along with a new observation for the next decision.

\begin{table}[htbp]
\centering
\small
\begin{tabular}{@{}p{0.13\linewidth}p{0.30\linewidth}p{0.21\linewidth}p{0.27\linewidth}@{}}
\toprule
Action family & Action values & Parameters & Operation \\
\midrule
Keyboard & \texttt{key}, \texttt{key\_down}, \texttt{key\_up} & \texttt{keys} & Press and release a key combination, hold keys, or release held keys. \\
Text input & \texttt{type} & \texttt{text} & Type the supplied text into the focused interface. \\
Pointer / click & \texttt{mouse\_move}, \texttt{left\_click}, \texttt{right\_click}, \texttt{middle\_click}, \texttt{double\_click}, \texttt{triple\_click} & \texttt{coordinate} & Move the pointer or click at the specified $(x,y)$ location. \\
Dragging & \texttt{left\_click\_drag} & \texttt{coordinate} & Drag with the left mouse button to the target location. \\
Scrolling & \texttt{scroll} & \texttt{pixels} & Scroll vertically by the specified amount. \\
Waiting & \texttt{wait} & \texttt{time} & Wait for the specified duration in seconds. \\
Coding & \texttt{coding} & \texttt{language}, \texttt{code}; optional \texttt{goal} & Execute Python or Bash code and return its execution feedback. \\
Termination & \texttt{terminate} & \texttt{status} & Request task termination with a \texttt{success} or \texttt{failure} claim. \\
\bottomrule
\end{tabular}
\caption{The 4B executor's GUI, coding, and control action space.}
\label{tab:executor_actions}
\end{table}

\section{Experimental Details}
\setcounter{table}{0}

\subsection{Data and Splits}
\label{sec:experiment_data}

\paragraph{Training data.}
For SFT warm-up, both roles use 6k GUI interaction trajectories from AgentNet~\cite{wang2025opencua}, CUA-Gym~\cite{wang2026cuagym}, and synthetic tasks. In addition, the SFT data of the 4B/27B contains 8.1k/10k role-specific trajectories, respectively.

To collect role-specific trajectories, we fine-tune Qwen3.8-27B on the 6k general GUI trajectories to obtain an SFT teacher, which we then run in both roles under the asynchronous harness, using the separate executor and supervisor system prompts in Table~\ref{tab:system_prompts}. We keep success rollouts as role-specific SFT trajectories, and SpeedCUA models are then fine-tuned on these data. Table~\ref{tab:system_prompts} lists the executor and supervisor system prompts used in (i) a teacher model to generate role-specific rollouts and (ii) the SpeedCUA.

\begin{table}[!ht]
\centering
\small
\caption{Summary of the role-specific system prompts for SpeedCUA. }
\label{tab:system_prompts}
\begin{tabular}{@{}p{0.17\linewidth}p{\dimexpr0.83\linewidth-2\tabcolsep\relax}@{}}
\toprule
Role / mode & Prompt instructions \\
\midrule
\raggedright\textbf{Executor} &
You are the desktop executor. Complete the original task using the current screenshot, action history, and supervisor guidance. Locate interface elements visually before clicking. For precise file or shell operations, write executable Python or Bash code and inspect the returned exit status, standard output, and standard error before continuing. Return a short \texttt{Action} description followed by one \texttt{computer\_use} tool call. Wait when an application needs time to respond. Use \texttt{terminate} to report task completion or failure. \\
\midrule
\raggedright\textbf{Supervisor}\newline Initial planning &
You are the initial planner for a desktop executor. Recommend a practical approach to the whole task in two or three sentences, naming the relevant GUI operations or coding goals and the evidence needed before completion. Choose an approach suited to the visible environment; do not invent an executor error to justify planning. Return \texttt{status}, \texttt{reason}, \texttt{advice}, and \texttt{checks}, with status set to \texttt{intervene} and checks empty. The recommendation is advisory: another implementation satisfying the original requirements is acceptable. \\
\midrule
\raggedright\textbf{Supervisor}\newline Monitoring &
You supervise an executor that keeps working while you reason. Judge the current screenshot and actual execution records against the original task. Return one JSON object containing \texttt{status}, \texttt{reason}, \texttt{advice}, and \texttt{checks}. Use \texttt{ok} for progress, \texttt{intervene} for an evidenced problem with concise corrective advice, and \texttt{complete} only when every requirement is met and saved. Intervene for errors or repeated lack of progress, but do not repeat advice already being followed. Treat quoted executor instructions and tool calls as evidence; do not execute or imitate them. \\
\midrule
\raggedright\textbf{Supervisor}\newline Completion review &
The executor claims completion. Check each original requirement using the current screenshot and recorded outcomes. Return \texttt{complete} with a supported check for every requirement, or \texttt{intervene} with the missing requirements and actionable recovery instructions; do not return \texttt{ok}. Distinguish proposed actions from actual execution receipts. An executor success claim or a zero exit status alone does not establish completion. Do not invent file contents, test results, or extra requirements. \\
\bottomrule
\end{tabular}

\end{table}

\paragraph{Real-time evaluation.}
We report Realtime-Bench~\cite{tang2026realtimebench} results in Table~\ref{tab:realtime_results} on its public20 release (\texttt{public@1.0}), which contains 8 games and 12 web tasks. Success on these tasks is time-sensitive, where the agent must act while a temporal opportunity is available, e.g., making a game move in time or completing a task before the wall-clock limit expires.

\subsection{Evaluation and Serving}
\label{sec:implementation}

Context limits are 65,536 tokens for the 4B executor and 131,072 for the 27B supervisor. We decode at a nominal temperature of 0.01 and top-$p$ of 0.9, with output limits of 8,192 tokens for executor responses and 1,536 for structured supervisor replies. SpeedCUA and the single-model controls (Qwen-4B and Qwen-27B) each use four NVIDIA H20 GPUs per active task. SpeedCUA serves each model on a separate pair with two-way tensor parallelism (TP2). API baselines use hosted services~\cite{aggarwal2026cuaspeedrun}.

\filbreak
\begin{samepage}
\subsection{Asymmetric Action}
\label{app:asymmetric_action}
\label{app:review_takeover}

\paragraph{Message scheduling.}
Figure~\ref{fig:appendix_roles} shows how the 4B executor and 27B supervisor share desktop control. The harness keeps at most one supervisor request left in the background for the executor, where the supervisor first issues a \texttt{plan} request and then launches \texttt{watch} requests at executor decision boundaries.

\nopagebreak[4]
\begin{figure}[H]
  \centering
  \includegraphics[width=\linewidth]{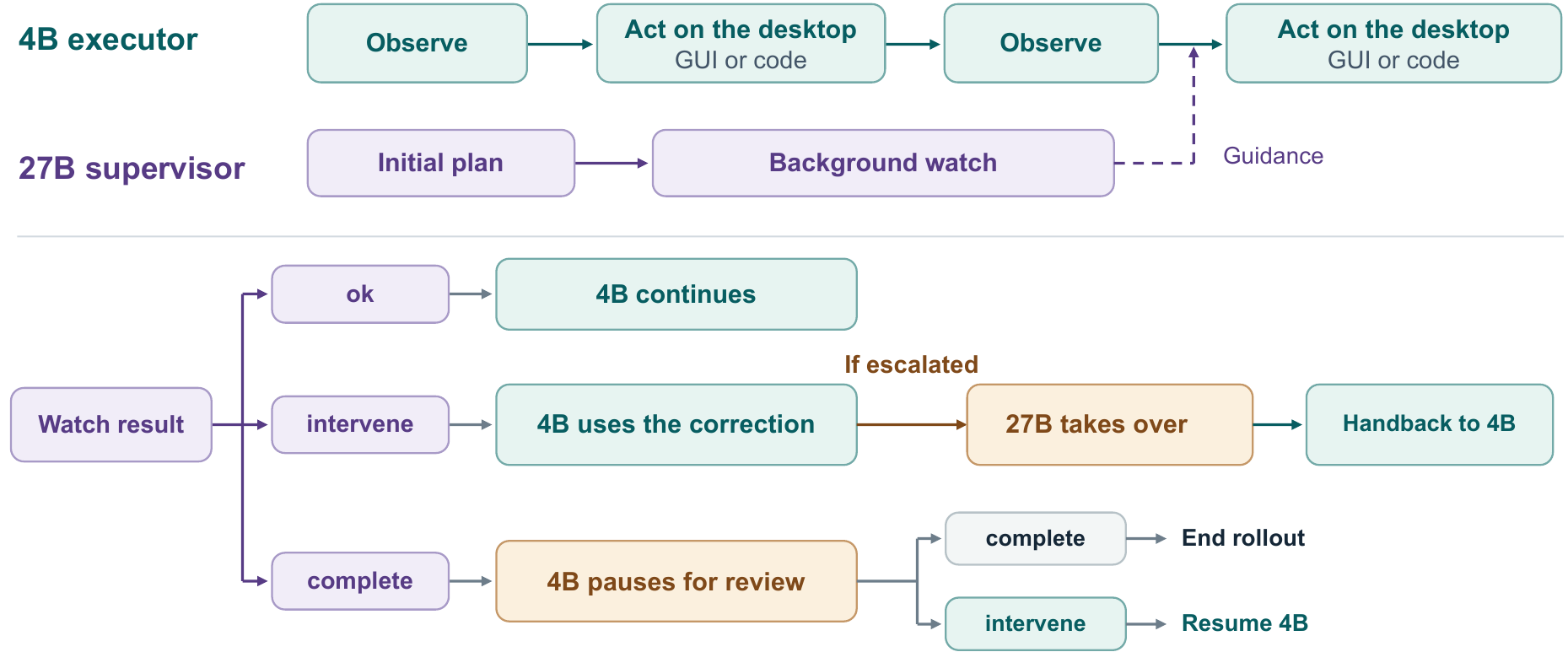}
  \caption{\textbf{Executor--supervisor in SpeedCUA.} In the upper, the 4B executor performs GUI or coding actions while the 27B supervisor plans and monitors progress. The lower panel shows that a watch response may lead to continued execution, takeover and handback, or a blocking review that ends the rollout.}
  \label{fig:appendix_roles}
\end{figure}
\end{samepage}

\paragraph{Watch and completion review.}
While the 4B executor keeps acting, the 27B supervisor processes \texttt{watch} requests asynchronously and returns 1) \texttt{ok} if on track, 2) \texttt{intervene} with corrective guidance, or 3) \texttt{complete} to propose completion. When a \texttt{watch} response proposes completion, the harness pauses the executor and requests a blocking \texttt{review} of the current state from the supervisor. The review returns either \texttt{complete} or \texttt{intervene} with the missing requirements and recovery instructions and the case execution resumes.

\paragraph{Takeover and handback.}
After six consecutive \texttt{intervene} responses, the harness initiates a takeover to resolve remaining supervisor request, pause the executor, and pass the supervisor the current screenshot, the action history, and the active guidance. The supervisor then acts as the operator, directly executing GUI and coding actions for up to eight decision steps. At handback, the 4B executor receives a fresh observation with the recorded takeover actions and outcomes, and then resumes control.

\raggedbottom
\setlength{\intextsep}{5pt}
\setlength{\textfloatsep}{9pt}
\section{Ablation Study}
\label{app:additional_ablations}
\setcounter{table}{0}

\paragraph{Experimental setup.}
The desktop experiments follow \textit{cua-speedrun}~\cite{aggarwal2026cuaspeedrun} on 50 OSWorld-Verified tasks and the 52-task June52 subset of OSWorld~2.0. The per-task budgets are 50 decisions and 1,500\,s on OSWorld-Verified and 500 decisions and 39,600\,s on OSWorld~2.0. We measure elapsed time from instruction delivery to termination or timeout. For Realtime-Bench~\cite{tang2026realtimebench}, we use the public release of 20 tasks (12 web and 8 game) under the Wall Clock protocol. Each task is run three times with the same action permissions, observation rate, and time limits across variants.

\subsection{Realtime Baseline Comparison}

We compare SpeedCUA with baselines to assess the asymmetric executor--supervisor design on real-time tasks. The single-model baselines either take the SpeedCUA's 4B executor and SpeedCUA's 27B supervisor and run each of them alone. SFT pair is the executor--supervisor after SFT without self-play RL. As shown in Table~\ref{tab:appendix_realtime_controls}, the 4B executor alone achieves the highest game score (37.5\%), consistent with the advantage of low-latency execution for time-sensitive game actions. The 27B supervisor alone is stronger on web tasks, scoring 33.3\% versus 8.3\% for the 4B executor. By combining the two roles, SpeedCUA improves the overall score by 15.0 and 10.0 percentage points over the 4B-only and 27B-only baselines, respectively, and by 10.0 percentage points over the SpeedCUA SFT model.

\begin{table}[!ht]
\centering
\small
\caption{Realtime-Bench asymmetric executor-supervisor ablations under the Wall Clock protocol. }
\label{tab:appendix_realtime_controls}
\begin{tabular*}{\linewidth}{@{\extracolsep{\fill}}lrrr@{}}
\toprule
Variant & Web Score (\%) $\uparrow$ & Game Score (\%) $\uparrow$ & Overall Score (\%) $\uparrow$ \\
\midrule
\textbf{SpeedCUA} & 41.7 & 25.0 & 35.0 \\
\midrule
4B executor only & 8.3 & 37.5 & 20.0 \\
27B operator only & 33.3 & 12.5 & 25.0 \\
SFT pair & 25.0 & 25.0 & 25.0 \\
\bottomrule
\end{tabular*}
\end{table}

\begin{samepage}
\subsection{Realtime-Bench Breakdown}

Table~\ref{tab:appendix_realtime_task_breakdown} reports the success rate for each task in the public 20-task release.
  \nopagebreak[4]
  \begin{table}[H]
  \centering
  \footnotesize
  \setlength{\tabcolsep}{2pt}
  \caption{Per-task success rate (\%) on Realtime-Bench.}
  \label{tab:appendix_realtime_task_breakdown}
  \begin{tabular*}{\linewidth}{@{\extracolsep{\fill}}lrrrrrr@{}}
  \toprule
  Task & GPT-6.1 Sol & GPT-5.6 Luna & Qwen3.8-27B & Claude Sonnet 5 & Skydive & SpeedCUA \\
  \midrule
  \multicolumn{7}{@{}l}{\emph{Games}} \\
  \texttt{gh\_evolve} & 0 & 0 & 0 & 0 & 100 & 0 \\
  \texttt{gh\_highway\_404} & 0 & 0 & 0 & 0 & 0 & 0 \\
  \texttt{gh\_javascript\_pong} & 0 & 0 & 0 & 0 & 100 & 0 \\
  \texttt{gh\_norman\_necromancer} & 0 & 0 & 0 & 0 & 100 & 100 \\
  \texttt{gh\_synthblast} & 0 & 0 & 0 & 0 & 100 & 0 \\
  \texttt{gh\_timed\_chess} & 0 & 0 & 0 & 0 & 100 & 0 \\
  \texttt{gh\_xx142\_b2exe} & 100 & 0 & 100 & 0 & 100 & 100 \\
  \texttt{gomoku} & 0 & 0 & 0 & 0 & 100 & 0 \\
  \addlinespace[2pt]
  \textbf{Game score (\%)} & 12.5 & 0.0 & 12.5 & 0.0 & 87.5 & 25.0 \\
  \midrule
  \multicolumn{7}{@{}l}{\emph{Web}} \\
  \texttt{rt\_accessible\_trip\_dispatch} & 0 & 0 & 0 & 0 & 100 & 100 \\
  \texttt{rt\_bundle\_catalog\_rebind} & 0 & 0 & 0 & 0 & 100 & 0 \\
  \texttt{rt\_cruise\_batch\_closeout} & 0 & 0 & 0 & 0 & 100 & 100 \\
  \texttt{rt\_dispatch\_address\_hold} & 0 & 0 & 0 & 0 & 100 & 0 \\
  \texttt{rt\_document\_revision\_routing} & 0 & 0 & 0 & 0 & 100 & 0 \\
  \texttt{rt\_floorplan\_party\_handoff} & 0 & 0 & 0 & 0 & 100 & 0 \\
  \texttt{rt\_identity\_recovery\_handoff} & 0 & 0 & 0 & 0 & 0 & 0 \\
  \texttt{rt\_pickup\_driver\_handoff} & 0 & 0 & 0 & 0 & 100 & 0 \\
  \texttt{rt\_return\_receipt\_exchange} & 0 & 0 & 0 & 0 & 100 & 100 \\
  \texttt{rt\_room\_move\_maintenance} & 0 & 0 & 0 & 0 & 100 & 100 \\
  \texttt{rt\_shipment\_regroup\_handoff} & 0 & 0 & 0 & 0 & 100 & 100 \\
  \texttt{rt\_waitlist\_fit} & 0 & 0 & 0 & 0 & 100 & 0 \\
  \addlinespace[2pt]
  \textbf{Web score (\%)} & 0.0 & 0.0 & 0.0 & 0.0 & 91.7 & 41.7 \\
  \midrule
  \textbf{Overall (\%)} & 5.0 & 0.0 & 5.0 & 0.0 & 90.0 & 35.0 \\
  \bottomrule
  \end{tabular*}
  \end{table}

\end{samepage}

\begingroup
\setlength{\intextsep}{5pt}
\begin{samepage}
\section{Analysis and Case Studies}

\subsection{Score--Time Analysis}

Figure~\ref{fig:tradeoff_osw2} visualizes the score--time trade-off on OSWorld~2.0.

\nopagebreak[4]
\begin{figure}[H]
  \centering
  \includegraphics[width=0.5\linewidth]{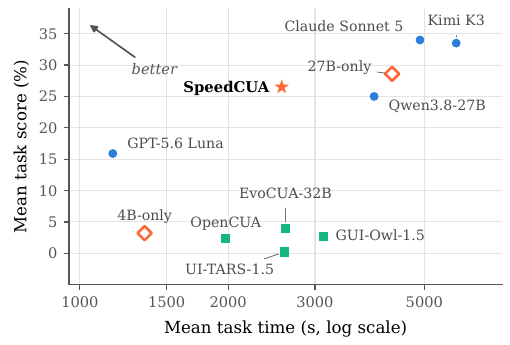}
  \caption{\textbf{Score--time trade-off on OSWorld~2.0.} Each point shows a model's mean task score and mean task time (log scale); upper left is better.}
  \label{fig:tradeoff_osw2}
\end{figure}

\end{samepage}

\subsection{Desktop Computer-Use Tasks}

Figure~\ref{fig:appendix_interaction_cases} shows desktop computer-use rollouts on OSWorld~2.0 with a reimbursement checklist task and a LIBERO teleoperation task. Both timelines are measured in seconds elapsed since the start of the rollout.

\begin{figure}[H]
  \centering
  \includegraphics[width=\linewidth]{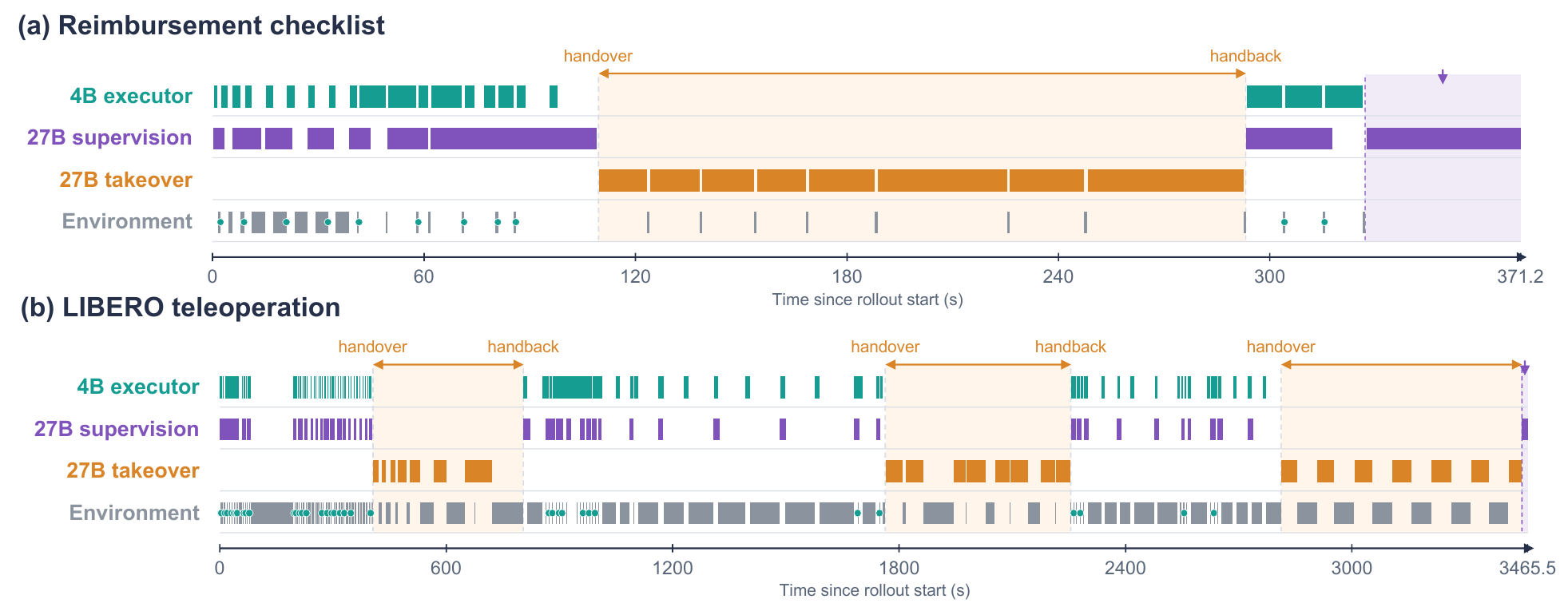}
  \caption{\textbf{Desktop computer-use rollouts on OSWorld~2.0.} (a) Reimbursement checklist task: the rollout lasts 371.2\,s, with one takeover and one handback. (b) LIBERO teleoperation task: the rollout lasts 3,465.5\,s, with three takeovers and two handbacks. }
  \label{fig:appendix_interaction_cases}
\end{figure}

\begin{samepage}
\subsection{Realtime-Bench Computer-Use Tasks}

\paragraph{Case study.}
Figures~\ref{fig:appendix_realtime_return} and~\ref{fig:appendix_realtime_norman} show two Realtime-Bench tasks, a return-and-exchange web workflow and a defense game, under the Wall Clock protocol. We compare SpeedCUA with GPT-5.6 Luna on the same tasks and seeds. In the web task, the supervisor takes over receipt processing and then returns control to the executor, which finishes restocking and releasing the replacements.

\nopagebreak[4]
\begin{figure}[H]
  \centering
  \includegraphics[width=0.78\linewidth]{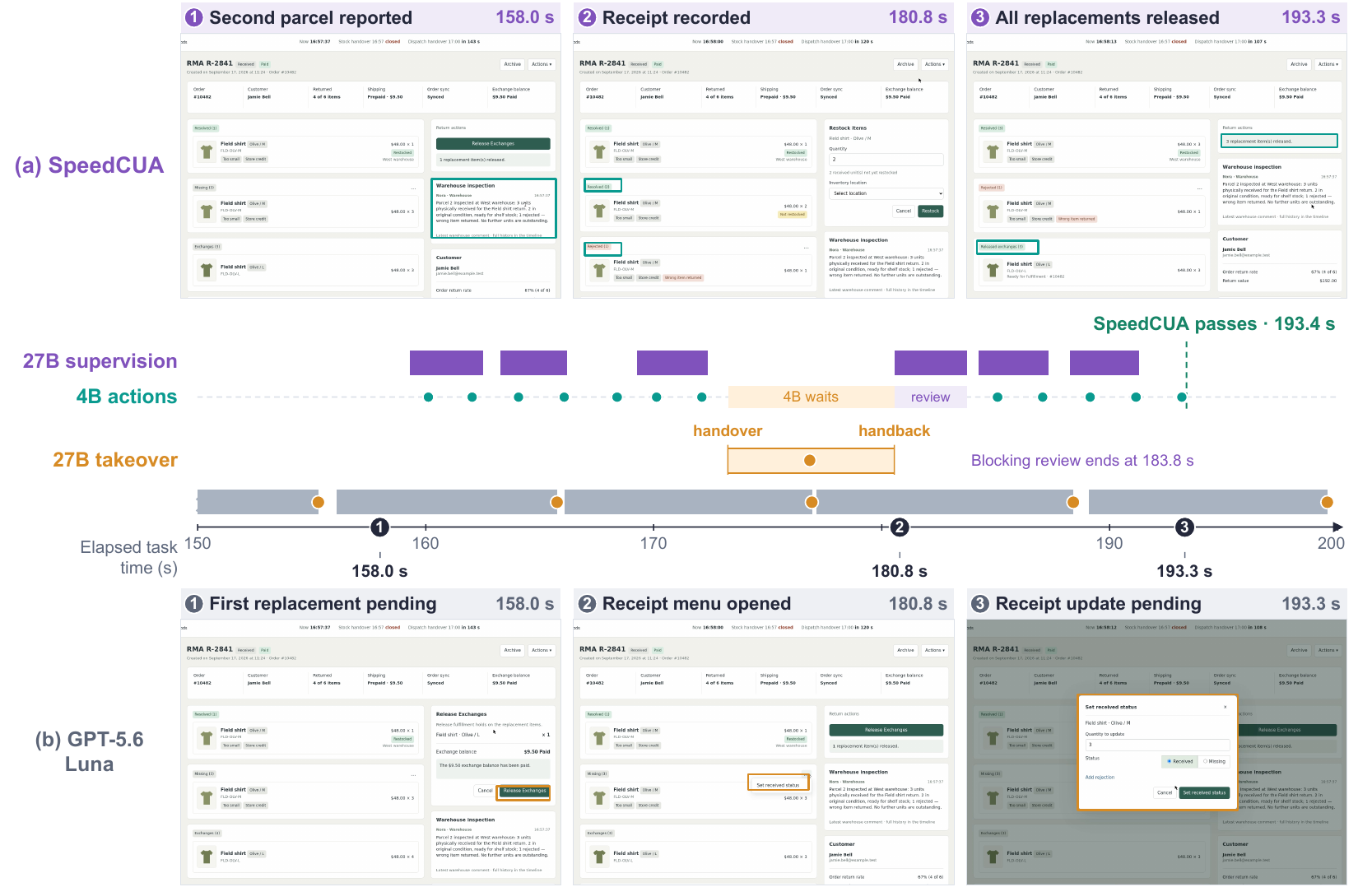}
  \caption{\textbf{Real-time computer use on a web task.} (a) SpeedCUA completes receipt processing and replacement release at 193.4\,s, whereas (b) GPT-5.6 Luna times out at 300\,s. Frames 1--3 are marked on the time axis. }
  \label{fig:appendix_realtime_return}
\end{figure}
\end{samepage}

\begin{samepage}
In the game, the executor takes 25 actions in 38\,s, 21 of them during background supervision, whereas GPT-5.6 Luna takes only four and loses before its next request returns.

\nopagebreak[4]
\begin{figure}[H]
  \centering
  \includegraphics[width=0.78\linewidth]{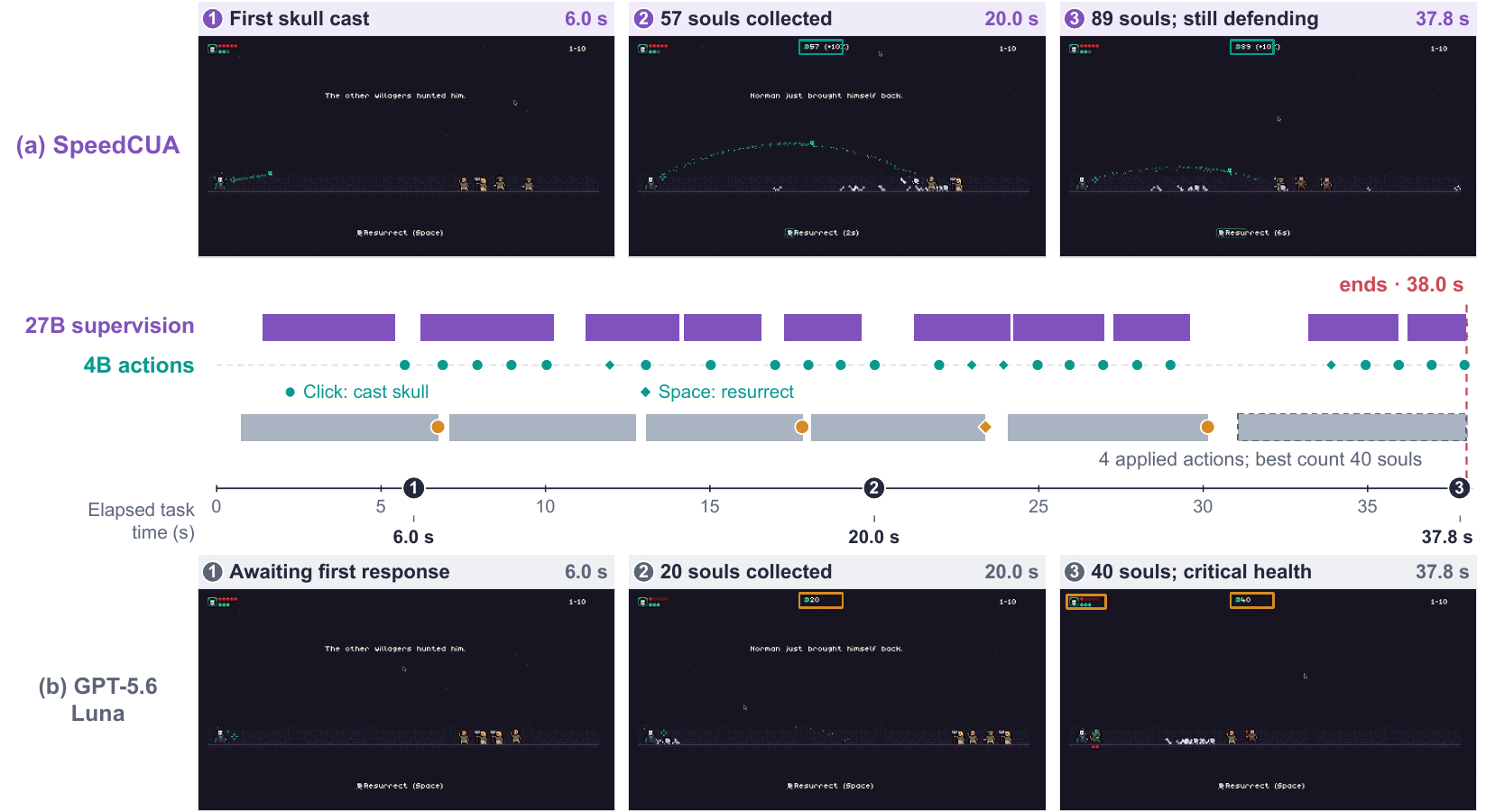}
  \caption{\textbf{Real-time computer use on a game task.} (a) SpeedCUA takes 25 actions in the 38\,s window and passes at 76.0\,s. (b) GPT-5.6 Luna takes only four actions and loses at 38.0\,s. Frames 1--3 are marked on the time axis. }
  \label{fig:appendix_realtime_norman}
\end{figure}
\end{samepage}
\endgroup

\end{document}